\pdfoutput=1
\documentclass[letterpaper,10pt,conference]{ieeeconf}
\IEEEoverridecommandlockouts
\usepackage[T1]{fontenc}
\usepackage{newtxtext,newtxmath}
\usepackage{amsmath,array}
\usepackage{graphicx,booktabs,xcolor}
\usepackage[noadjust]{cite}
\usepackage{siunitx}
\usepackage[final,tracking=false]{microtype}
\usepackage[hidelinks,bookmarksnumbered]{hyperref}
\hypersetup{pdftitle={Dive2Sky: Onboard Closure for Agent-Operated Aerial Manipulation},pdfauthor={Rui Jin, Haoran Zhao, Zekun Yang, Zetong Huang, Lihua Xie},
  pdfkeywords={Aerial manipulation, autonomous agents, mobile manipulation, motion and path planning}}
\newcommand{\sys}{Dive2Sky}
\newcommand{\panel}[1]{\textbf{(#1)}}
\newcommand{\skill}[1]{\textsc{#1}}

\graphicspath{{figures/}}
\title{\Large\bfseries \sys{}: Onboard Closure for Agent-Operated Aerial Manipulation}
\author{Rui Jin, Haoran Zhao, Zekun Yang, Zetong Huang, and Lihua Xie\\[2pt]
\normalsize Nanyang Technological University}

\begin{document}
\bstctlcite{fullauthorctl}
\maketitle
\thispagestyle{empty}
\pagestyle{empty}

\begin{abstract}
General-purpose computer-use agents can operate robot arms without robot-specific training by iterating over deciding, acting, and correcting.
This iteration presupposes a robot that can hold any intermediate state while a decision is pending.
An aerial manipulator can hold only a hover clear of the scene: its cameras move with the body, a rotor strike cannot be undone, and disturbances near contact risk slips and drops.
We present \sys{}, built on onboard closure: every request starts and ends in hover, and nothing in between waits for the agent.
The agent decides what to do by requesting a skill at an image pixel; the vehicle decides how to act and verifies whether it succeeded.
It keeps the selection valid as its viewpoint changes, declines any manipulation failing a whole-body rotor-clearance check before moving, and confirms the outcome, reporting unclear rather than guessing.
In one real-time simulation episode, the agent moved an object from a drawer to a workbench across rooms in 16 requests, recovering from an induced drop detected on board.
On public benchmarks, it completed 39 of 40 episodes across four AM-Bench tasks under a 15-min limit and reached both goals in 36 of 48 CrossFly navigation questions with zero rotor contact.
\end{abstract}

\section{Introduction}
\label{sec:intro}
Aerial manipulators combine the reach of a multirotor with the dexterity of an arm~\cite{ollero2022past,ruggiero2018aerial}, and can operate where ground access is limited or absent.
Many such tasks are long-horizon and open-ended, often combining visual search, physical interaction, and object transport.
Offline approaches either train policies on task or skill demonstrations~\cite{wang2026ambench,tucker2026airvla,guo2026scenescale} or refine coding-agent programs in simulation~\cite{lee2026flybycode}, yet object states and faults such as a dropped item emerge only in flight.
To respond online, general-purpose agents decide from images without robot-specific training~\cite{hu2026via,chu2026openrua,chen2026showharness,jia2026superservo}, but have mostly been shown on fixed-base arms or ground platforms.

\begin{figure*}[!t]
\centering
\includegraphics[width=\textwidth]{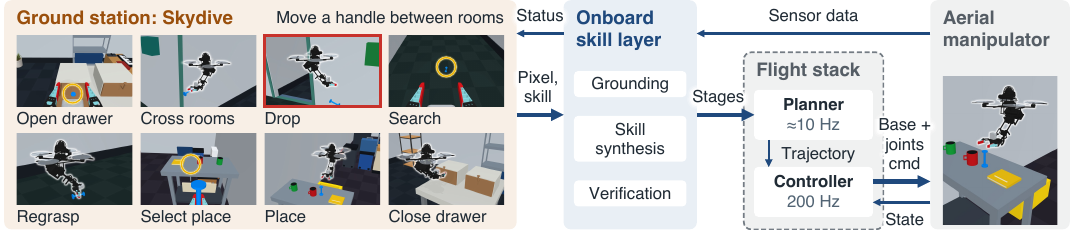}
\caption{System loop. The agent selects a pixel and requests a skill on a web panel, the onboard skill layer grounds, executes, and verifies the request through the flight stack of the platform, and a status closes the loop. The frames show the simulated episode of Sec.~\ref{sec:experiments}, operated by the agent: after an induced drop in a drawer transfer, the handle is found again and delivered (vehicle outline added).}
\label{fig:system}
\end{figure*}

On a fixed-base arm, an agent iterates by deciding, acting, and correcting~\cite{chu2026openrua,chen2026showharness}; recent work shortens~\cite{guo2026fastrua,qian2026specrua} or overlaps rounds with motion~\cite{yao2026streamrua}.
These methods presuppose a robot that can hold any intermediate state or absorb trial corrections while a decision is pending.
A multirotor, by contrast, cannot wait in mid-motion, close-range, or contact states: coupled dynamics prevent pausing mid-flight, rotor strikes are irreversible, and flight or interaction disturbances risk slips and drops.
It can wait safely only in a hover clear of the scene, costing flight time.
Once the vehicle leaves hover, each request must therefore handle in-flight corrections and faults on board, extending supervisory control~\cite{ferrell1967supervisory}.
A request is \emph{closed on board} when the vehicle declines it beforehand or grounds, executes, and verifies it without further input, ending in hover with a status.
Agent reasoning time then enters task duration, not request execution.

Yet closing a request on board still raises three challenges: grounding, executing, and verifying each need information unavailable from the displayed image, however fast the agent is.
\emph{Grounding:} the selected image is stale by the time the vehicle acts; stand-off selection carries attitude-induced error, cameras tilt with every acceleration, and the arm eventually hides the target, so the target estimate must persist and be refined during approach (\emph{persistence}).
\emph{Executing:} because the arm is short and the rotor disks span several times the gripper width, a reachable grasp can still collide; since rotor strikes are irreversible, whole-body clearance must be verified before motion, declining infeasible requests (\emph{feasibility}).
\emph{Verifying:} a held object can slip out of view in transit, and a placed one is often occluded by the arm or container; outcomes and faults must therefore be assessed on board and reported with the status, flagging unclear cases rather than guessing (\emph{verifiability}).
These properties place each decision where its information resides: the agent decides what to do, while the vehicle decides how to act and verifies whether it succeeded.

To address these challenges, we present \sys{}, a system organized around onboard closure (Fig.~\ref{fig:system}).
A computer-use agent, Skydive~\cite{openai2026skydive}, operates through the same web panel as a human operator, requesting a skill at a displayed image pixel rather than commanding poses, waypoints, or velocities.
Our contributions are as follows.
\begin{enumerate}
\item A formulation of onboard closure for agent-operated aerial manipulation, establishing persistence, feasibility, and verifiability as the conditions a closed request must meet (Sec.~\ref{sec:overview}).
\item An onboard skill layer designed to meet these conditions: an approach-refined click anchor (Sec.~\ref{sec:grounding}), whole-body skill synthesis with rotor-clearance checks (Sec.~\ref{sec:skills}), and three-valued outcome confirmation with fault reporting for recovery (Sec.~\ref{sec:verification}).
\item Experiments in real-time simulation: comparisons with published policies on AM-Bench and CrossFly, and an agent-operated transfer across rooms with recovery from an induced drop detected on board, tracing the corrections, confirmations, and fault reports of each request (Sec.~\ref{sec:experiments}).
\end{enumerate}

\section{Related Work}
\label{sec:related}
\emph{Agents that operate robots.}
In supervisory control, a human operator specifies goals while a local controller completes the motion~\cite{ferrell1967supervisory}.
To automate goal selection, foundation models output skills~\cite{ichter2022saycan}, image points~\cite{yuan2025robopoint}, or continuous actions~\cite{black2025pi0}, but typically rely on robot-specific training data.
Robot-use agents instead invoke general-purpose models directly through visual interfaces~\cite{hu2026via,chu2026openrua,chen2026showharness,jia2026superservo}, with follow-up work reducing decision latency~\cite{guo2026fastrua,qian2026specrua} or streaming deliberation alongside motion~\cite{yao2026streamrua}.
Even with lower latency or streaming, these loops target ground or fixed-base robots that can pause mid-motion and absorb trial corrections; concurrent work applies Skydive to aerial navigation~\cite{lou2026aerodive} without manipulation.
A multirotor cannot wait near contact or tolerate trial collisions, and body motion shifts stand-off clicks off the target; \sys{} instead closes pixel-grounded manipulation requests between hovers with anchor refinement, rotor-clearance checks, and three-valued verification.

\emph{Aerial manipulation.}
Model-based aerial manipulation planners compute dynamically feasible whole-body motions given a prespecified end-effector trajectory or terminal state~\cite{seo2017trajectory,welde2021taskspace,jin2026quadhand}.
To avoid hand-specified goals, policy learning~\cite{wang2026ambench,tucker2026airvla,guo2026scenescale} and coding-agent pipelines~\cite{lee2026flybycode} synthesize task behaviors offline, whereas online frameworks either select from predefined flight-safe skills (AERMANI-VLM~\cite{mishra2025aermani}) or circle a detected object in a dedicated grasping pipeline to score collision-checked grasps (AeroGrab~\cite{singh2026aerograb}).
When a general-purpose agent instead requests picking, placing, pushing, or pulling from a single clicked pixel, with neither a viewing flight nor a predefined terminal state, the vehicle must find a whole-body pose whose arm reaches the target while its wide rotor disks clear nearby obstacles.
\sys{} does this by enumerating the arm-pitch redundancy to complete pixel-derived end-effector candidates into whole-body states and checking rotor-envelope clearance along the approach; if none is feasible, the request is declined before moving so the agent can adapt.

\emph{Verification and recovery.}
Execution monitoring detects failures from multimodal signals on ground manipulators~\cite{park2018anomaly} or, in aerial pick-and-place, from end-effector contact sensing with per-phase fallbacks~\cite{garimella2021reliability}.
Contact cues, however, apply only while the object is held and cannot confirm placement after release, whereas visual checks are often blocked by a container rim or the arm.
Active viewpoint planning moves the camera to look past occlusions (e.g., for grasping~\cite{breyer2022closed}), yet multi-step aerial tasks still require judging whether post-motion evidence suffices and choosing recovery beyond fixed fallbacks after a fault.
In \sys{}, post-motion checks report \emph{yes}, \emph{no}, or \emph{unclear} instead of guessing when the target is occluded; the agent can request clearance-checked oblique views to look inside a container, and in-flight faults halt the vehicle in hover so the agent can recover via further requests.

\section{Onboard Closure}
\label{sec:overview}
On the web panel (Figs.~\ref{fig:system}, \ref{fig:bench}a), the agent views the nose and wrist camera streams at \SIrange{2}{3}{Hz} and issues requests.
The skill layer converts each request into \emph{stages}---gripper keyframes or timed trajectories with jaw and flight/contact modes tracked by the flight stack---and returns a status.

\emph{Request.}
A request consists of a skill, a selection, and optional parameters.
The skills are five primitives, \skill{navigate}, \skill{pick}, \skill{place}, \skill{push}, and \skill{pull}; the reported panel also offers individual motion controls and three shortcuts---combined pick-and-place, inspection view, and retreat---that reuse primitive motions.
The selection $(c,\mathbf{u},k)$ is a pixel $\mathbf{u}$ in image $k$ of camera $c$; a \skill{navigate} can instead name a stored place.
A skill request carries no pose, waypoint, or velocity.

\emph{Status.}
A status reports the request outcome with a reason and, for \skill{pick} or \skill{place}, confirms the expected result as \emph{yes}, \emph{no}, or \emph{unclear}.
A request that fails before any motion is commanded is \emph{declined}.

\begin{figure}[!t]
\centering
\includegraphics[width=\columnwidth]{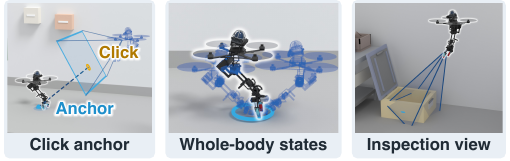}
\caption{Onboard components (Secs.~\ref{sec:grounding}--\ref{sec:verification}). Left: world-frame anchor refined as the vehicle moves from the click pose (ghost). Middle: clearance-checked whole-body states for one grasp (blue: alternatives). Right: oblique wrist view past a container rim (scripted run; left and middle from Fig.~\ref{fig:system}).}
\label{fig:method}
\end{figure}

\emph{Problem statement.}
Let $\mathbf{q}=(\mathbf{p},\psi,\boldsymbol{\theta})$ collect the world-frame base position $\mathbf{p}\in\mathbb{R}^3$, yaw $\psi$, and arm angles $\boldsymbol{\theta}=(\theta_1,\theta_2,\theta_3)$ of two pitch joints and one roll joint.
Given a request with a selection $(c,\mathbf{u},k)$, the stored image $k$ with its depth and camera pose, and the current hover state $\mathbf{q}_0$, the vehicle must either compute a motion such that
\begin{enumerate}
\item it stays anchored to the object or surface selected in image $k$ despite later motion (persistence),
\item every state along it keeps a clearance margin between the rotors and modeled obstacles (feasibility), and
\item the expected result is evaluated on board after the motion, with faults reported (verifiability),
\end{enumerate}
or decline the request before moving.
Whether executed or declined, the vehicle finishes in hover and returns a status; such a request is \emph{closed on board}.
Once accepted, it runs without further agent input and may be queued, while the agent can stop any skill at any time.
Fig.~\ref{fig:method} shows the three components providing these properties (Secs.~\ref{sec:grounding}--\ref{sec:verification}); key parameters are listed in Table~\ref{tab:params}.

\section{Persistent Grounding}
\label{sec:grounding}
A click is made on an image but acted on in the world: later, from another pose, and finally without sight of the target.
Grounding thus settles what the click referred to, where that is now, and when a motion in progress may change.

\emph{A selection belongs to its image.}
A selection refers to the image that the panel displays at the moment of the click, not to the one that the vehicle has captured when the request arrives.
The vehicle therefore buffers the recent images of each camera with their depth and with the camera pose $(\mathbf{R}_{ck},\mathbf{t}_{ck})$ estimated at capture, and $(c,\mathbf{u},k)$ indexes this buffer.
With the intrinsic matrix $\mathbf{K}_c$, the homogeneous pixel $\tilde{\mathbf{u}}$, and the depth $z_k(\mathbf{u})$, the selected point in the world frame is
\begin{equation}
\mathbf{x}=\mathbf{t}_{ck}+z_k(\mathbf{u})\,\mathbf{R}_{ck}\mathbf{K}_c^{-1}\tilde{\mathbf{u}} .
\label{eq:backproject}
\end{equation}
Resolved with the depth and pose of its own image, the selection is unaffected by later motion of the vehicle; a selection whose image has expired is declined.
A click on a surface proposes a release site; for an object click, the valid depth pixels of its given instance mask are back-projected, and their horizontal median initializes the \emph{anchor} $\hat{\mathbf{a}}\in\mathbb{R}^2$ (contact height is chosen in Sec.~\ref{sec:skills}).

\emph{An anchor is an estimate, not a coordinate.}
The anchor carries the pose and depth errors of the stand-off at which it was selected, so the vehicle refines it while approaching.
The target is assumed static until it is touched, and its horizontal position is estimated with one variance $P_i$ per axis $i\in\{x,y\}$, initialized from $\sigma_m^2(d)$.
Whenever the mask is visible, the horizontal median $\mathbf{m}=(m_x,m_y)$ of its points updates the estimate with gain $G_i$ as
\begin{equation}
G_i=\frac{P_i}{P_i+\sigma_m^2(d)},\,
\hat a_i\leftarrow\hat a_i+G_i(m_i-\hat a_i),\,
P_i\leftarrow(1-G_i)P_i ,
\label{eq:anchor_update}
\end{equation}
\begin{equation}
\sigma_m^2(d)=\sigma_0^2+\bigl(\varepsilon_R\,(d+d_0)\bigr)^2+\bigl(\sigma_z\,d^2\bigr)^2 ,
\label{eq:anchor_noise}
\end{equation}
where $\sigma_m^2$ is the measurement variance, $d$ the gripper-to-target distance, $d_0$ the camera-to-gripper offset, $\sigma_0$ a noise floor, $\varepsilon_R$ the camera attitude error over lever arm $d+d_0$, and $\sigma_z$ the depth-noise coefficient.
Both range-dependent terms shrink as the gripper closes in, from centimeters at a stand-off of meters to millimeters at the target.

\emph{A motion follows the estimate only beyond its uncertainty.}
Following every update would chase noise, and following none would execute a stale selection.
Within a motion segment, the estimate replaces the anchor $\mathbf{a}$ in use only if
\begin{equation}
\lVert\hat{\mathbf{a}}-\mathbf{a}\rVert>\max\bigl(\varepsilon_a,\,2\sqrt{P_x+P_y}\bigr),
\label{eq:anchor_gate}
\end{equation}
with a floor $\varepsilon_a$, while the gripper is open and near the target; each new segment starts from the current estimate.
Updates end where observation ends: each manipulation skill measures its target once more from its last stand-off, and inside a lock distance $d_\ell$, where the gripper occludes the target, the plan is locked.
A target that is lost before the lock is reacquired near the estimate, if necessary after a retreat that restores the view.
A \skill{navigate} request is grounded instead in a prior topological map of named places, routes, and viewpoints.

\section{Whole-Body Skill Synthesis}
\label{sec:skills}
A selected pixel and the name of a skill leave most of the motion open: where the base goes, how the arm is folded, and from which side the gripper arrives.
These choices are coupled, since a gripper pose fixes the base up to one degree of freedom and the base carries the rotors.
Every manipulation skill is therefore synthesized in the same way: proposed in the space of the gripper, completed to states of the whole body, and admitted by clearance.

\emph{Candidates in gripper space.}
A skill states what the gripper has to do relative to the anchor and generates alternatives from the points observed on the target: grasp poses around an object, release poses above a surface or an opening, or a grip on a movable part with a direction of motion.
Candidates that the observed geometry excludes are dropped, such as a grasp in which the target obstructs the palm or exceeds the jaw opening; downward grasps into a drawer keep the wrist pitch below vertical to avoid the yaw--roll singularity.

\emph{Completion and feasibility.}
At level hover, let $\mathbf{p}_e\in\mathbb{R}^3$ denote the gripper position, $(\psi_e,\beta,\gamma)$ its yaw, pitch, and roll, and $\mathbf{f}$ the arm forward kinematics in the yaw-aligned body frame.
A candidate is completed to a whole-body state by
\begin{equation}
\mathbf{p}=\mathbf{p}_e-\mathbf{R}_z(\psi_e)\mathbf{f}(\boldsymbol{\theta}),\;\;
\psi=\psi_e,\;\;\theta_1+\theta_2=\beta,\;\;\theta_3=\gamma ,
\label{eq:ik}
\end{equation}
where $\mathbf{R}_z(\psi_e)\in\mathrm{SO}(3)$ rotates about the vertical.
One degree of freedom remains, the split of $\beta$ between the two pitch joints.
It displaces the base at a fixed gripper pose and thereby changes the clearance of the rotors, so that it is enumerated within the joint limits.
A completed state $\mathbf{q}$ is feasible if
\begin{equation}
\min_{\mathbf{q}'\in\Pi(\mathbf{q}_0,\mathbf{q})}\operatorname{dist}\bigl(\mathcal{A}(\mathbf{q}'),\mathcal{O}\bigr)\ge d_{\mathrm{r}} ,
\label{eq:feasible}
\end{equation}
where $\Pi(\mathbf{q}_0,\mathbf{q})$ is the planned path from $\mathbf{q}_0$ through the approach to $\mathbf{q}$, $\mathcal{A}(\mathbf{q}')$ the rotor envelope, $\mathcal{O}$ the scene-supplied obstacle boxes, and $d_{\mathrm{r}}$ the clearance margin.
Among the feasible candidates of a \skill{pick}, the vehicle takes the one that best trades the fit of the grasp and the clearance of the rotors against the pitch of the gripper, the yaw to be turned, and the distance to be flown.
Without a feasible candidate, the request is declined before motion: the trial an arm makes in the world is made on the vehicle's model.

\begin{figure*}[!t]
\centering
\includegraphics[width=\textwidth]{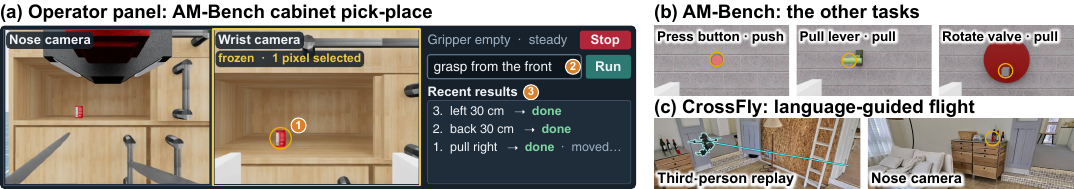}
\caption{Public benchmarks (rings: selected pixels). \panel{a} Operator panel in a recorded AM-Bench~\cite{wang2026ambench} cabinet run, redrawn in English: selected pixel (1), typed request (2), and returned status (3). \panel{b} Other tested AM-Bench tasks. \panel{c} CrossFly~\cite{duan2026crossfly}: third-person replay (cyan path) and nose camera of the same run.}
\label{fig:bench}
\vspace{-5pt}
\end{figure*}
\emph{Execution and contact.}
The platform, a simulated QuadHand~\cite{jin2026quadhand} with a three-joint arm and a parallel gripper, replans the base and arm motion with MINCO~\cite{wang2022minco} and halts on a timeout or an excessive tracking error.
Free flight and contact differ in actuation: in flight the vehicle tilts to accelerate, whereas during a \skill{pull} or \skill{push} contact the attitude stays level while a simulated lateral force emulates full actuation.

\section{Outcome Verification and Recovery}
\label{sec:verification}
A completed motion does not show that its purpose was achieved, and cameras that move with the body, behind the arm, often cannot show it either.
The vehicle therefore tests the purpose of each request against evidence of its own: after the motion, on demand, and while the motion runs.

\emph{Outcome as a tested claim.}
Each skill carries the change that it is meant to cause: after a \skill{pick} the target moves with the gripper, and after a \skill{place} it has left the gripper and rests at the selected place.
With $\mathcal{E}$ the valid depth points observed on the target after the motion, the confirmation returned with the status is
\begin{equation}
v=\begin{cases}
\text{\emph{yes}}, & \phi^{+}(\mathcal{E}),\\
\text{\emph{no}}, & \phi^{-}(\mathcal{E}),\\
\text{\emph{unclear}}, & \text{otherwise},
\end{cases}
\label{eq:confirm}
\end{equation}
where $\phi^{+}$ holds if the evidence establishes the change and $\phi^{-}$ if it refutes it.
Neither holds on insufficient evidence, that is, with too few points, under occlusion, or, after a \skill{place}, with the object not yet clear of the gripper, leaving an uncertain outcome unresolved rather than misreported.
A wrong \emph{yes} would end the task on a failure, and a wrong \emph{no} would provoke an attempt that disturbs a correct result.
For a release onto a surface, $\phi^{+}$ requires the observed object near the selected point at the surface height; for a container, within its opening and near its floor.

\emph{Evidence on demand.}
An \emph{unclear} result describes the view, not the scene, and the view can be changed.
On request, the vehicle moves its wrist camera to observe a region that its current views do not expose, such as the inside of a container behind its rim.
Views are ranked by the fraction of the region they expose, admitted through~\eqref{eq:ik} and~\eqref{eq:feasible} like other motions, and taken until the target is found or the region is covered.

\emph{Invariants during motion.}
While a request runs, the vehicle monitors the conditions under which its plan remains valid: the tracking error, the elapsed time, and, while an object is held, the opening of the fingers.
Fingers that close on nothing and stay closed are reported as a loss; this cue requires no object pose.
A violated condition ends the request in hover with a fault that names it.

\emph{Recovery by composition.}
Beyond a single automatic grasp retry, recovery decisions remain with the agent.
A fault or an unresolved result leaves the vehicle in hover, the state from which every request can start; whether to restore the view, to select again, to repeat the request, or to give up is decided by the agent and expressed in the same requests.
The agent also retains the responsibility for matching an object to the instruction and decides when the task is complete.

\section{Experiments}
\label{sec:experiments}
\begin{figure*}[!t]
\centering
\includegraphics[width=0.96\textwidth]{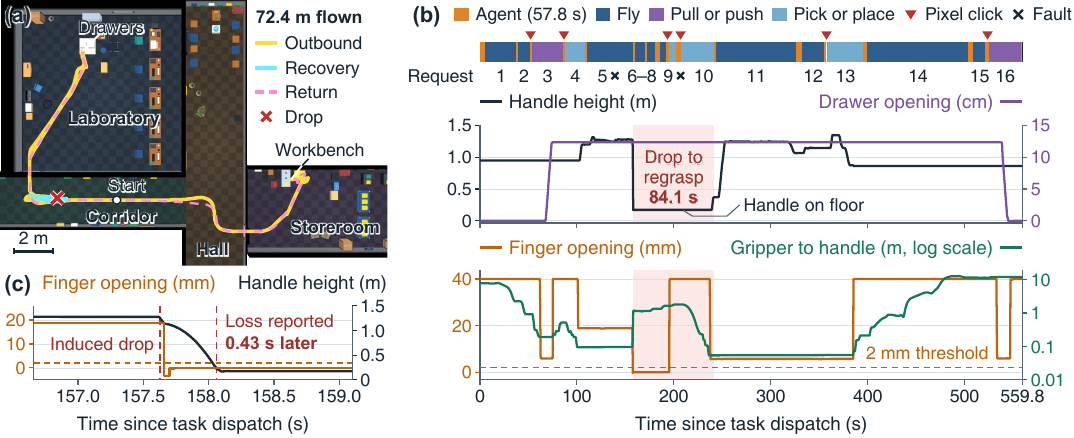}
\caption{The long-horizon episode of Sec.~\ref{sec:exp_long}, from the recorded logs. \panel{a} Flown route; the cross marks the induced drop. \panel{b} Who acts, with the requests numbered as in Table~\ref{tab:requests}, and the recorded state. \panel{c} The drop at the full log rate: the fingers close below the \SI{2}{mm} threshold and the loss is reported.}
\label{fig:episode}
\vspace{-5pt}
\end{figure*}
We ask whether requests closed on board suffice for contact tasks on a different vehicle (Sec.~\ref{sec:exp_ambench}), language-guided flight in clutter (Sec.~\ref{sec:exp_crossfly}), and recovery in a long-horizon task (Sec.~\ref{sec:exp_long}).
Skydive operates the panel in real-time simulation from a task instruction and a panel guide, without demonstrations; its memory is cleared before each run, and each reported run is a single completed trial.

\subsection{AM-Bench: Contact Skills}
\label{sec:exp_ambench}
\begin{table}[!t]
\centering
\caption{Key parameters of the long-horizon run (Sec.~\ref{sec:exp_long})}
\label{tab:params}
\footnotesize
\setlength{\tabcolsep}{3pt}
\begin{tabular*}{\columnwidth}{@{\extracolsep{\fill}}ll@{}}
\toprule
Parameter & Value\\
\midrule
Vehicle mass $m$; jaw opening; arm rest pitch & \SI{2.17}{kg}; \SI{8}{cm}; $\pm\SI{45}{\degree}$\\
Flight speed and acceleration limits & \SI{0.9}{m/s}, \SI{0.4}{m/s^2}\\
Depth noise (nose / wrist); yaw bias & $0.005z^2$ / $0.04z^2$; $\pm\SI{1}{\degree}$\\
Anchor gate $\varepsilon_a$; lock distance $d_\ell$ & \SI{5}{mm}; \SI{8}{cm}\\
Rotor clearance margin $d_{\mathrm{r}}$; simulated lateral force & \SI{3}{cm}; $\le 0.4\,mg$\\
Empty-finger drop cue (opening, duration) & $\le\SI{2}{mm}$, \SI{0.3}{s}\\
\bottomrule
\end{tabular*}
\par\smallskip
\begin{minipage}{\columnwidth}\footnotesize
Depth noise std.\ in meters at depth $z$.
\end{minipage}
\end{table}

\begin{table}[!t]
\centering
\caption{AM-Bench: success on four contact tasks}
\label{tab:ambench}
\footnotesize
\setlength{\tabcolsep}{3pt}
\begin{tabular*}{\columnwidth}{@{\extracolsep{\fill}}lcccc@{}}
\toprule
 & Button & Lever & Valve & Cabinet\\
\midrule
Best per task in~\cite{wang2026ambench} (\%) & 100 & 90 & 26.7 & 10\\
\sys{}, original limit, untimed & 10/10 & 10/10 & 9/10 & 0/10\\
\sys{}, original limit, real time & 1/10 & 0/10 & 0/10 & 0/10\\
\sys{}, \SI{15}{min}, real time & 10/10 & 10/10 & 9/10 & 10/10\\
\bottomrule
\end{tabular*}
\par\smallskip
\begin{minipage}{\columnwidth}\footnotesize
Baselines~\cite{wang2026ambench} use a wrist camera and 80 demonstrations per task (30 runs); \sys{} adds a body camera, depth, and the pass criterion without demonstrations. Limits are \SI{20}{s} (\SI{60}{s} for cabinet), where untimed excludes deliberation as in~\cite{wang2026ambench}. Cabinet succeeds once the held can enters the target, and offline replay confirms zero rotor or body contact.
\end{minipage}
\end{table}

AM-Bench~\cite{wang2026ambench} scores contact tasks by a state criterion under a time limit; we keep its simulator, fully actuated hexarotor, controller, and limits, attaching only our skill layer and panel.
Sensing is noise-free, and simulator segmentation is used only for the cabinet's can.
Four of its twelve tasks (Fig.~\ref{fig:bench}a, b) were selected to span the published success range, with ten new-seed episodes each.
On the three wall tasks, one selected pixel and a single \skill{push} or \skill{pull} complete every success (Table~\ref{tab:ambench}), including the valve, where the best published policy succeeds in a quarter of its runs; in the one miss, the onboard estimate overestimated the valve angle.
Time accounts for the gap across our Table~\ref{tab:ambench} rows: the original limits assume untimed inference, yet deliberation takes half or more of a \SI{20}{s} limit, while the cabinet task chains four or more requests past \SI{60}{s} on execution alone.

\subsection{CrossFly: Language-Guided Navigation}
\label{sec:exp_crossfly}
\begin{table}[!t]
\centering
\caption{CrossFly: navigation on 48 questions}
\label{tab:crossfly}
\footnotesize
\setlength{\tabcolsep}{3pt}
\begin{tabular*}{\columnwidth}{@{\extracolsep{\fill}}lcccccc@{}}
\toprule
 & Original & \multicolumn{5}{c}{Verified}\\
\cmidrule(lr){2-2}\cmidrule(l){3-7}
 & Both & Pick & Place & Both & Contact & Clean\\
\midrule
QwenOFT~\cite{duan2026crossfly} & 0 & 15 & 1 & 0 & 44 & 0\\
\quad with our avoidance & -- & 10 & 2 & 2 & 2 & 2\\
CrossFly-Agent~\cite{duan2026crossfly} & 10 & 29 & 9 & 9 & 42 & 4\\
\quad with our avoidance & -- & 24 & 11 & 6 & 2 & 6\\
Skydive with \sys{} & -- & 46 & 37 & 36 & 0 & 36\\
\bottomrule
\end{tabular*}
\par\smallskip
\begin{minipage}{\columnwidth}\footnotesize
Reach threshold is \SI{1}{m}; Clean counts contact-free Both, and dashes mark verified-only runs (4 label discrepancies, 6 blocked doorways).
Baselines use RGB and true-pose subtasks (100 steps, logging contacts); \sys{} adds depth, LiDAR, a wrist camera, and a place graph without subtasks ($\approx$\SI{12}{min}, stopping on contact).
\end{minipage}
\end{table}

CrossFly~\cite{duan2026crossfly} guides a UAV via language to carry an object between two places (Fig.~\ref{fig:bench}c); we evaluate navigation on its 48 released questions from scenes seen in baseline training.
Unlike the collision-free kinematic evaluation in~\cite{duan2026crossfly}, all methods fly our vehicle in MuJoCo~\cite{todorov2012mujoco} with collisions enabled and noise-free sensing; inputs, rules, and ten verified questions are detailed in Table~\ref{tab:crossfly}.
Even on seen scenes with true-pose subtask cues, the released policies---trained without collisions---incur rotor contact in most runs.
Filtering their steps with our avoidance without retraining eliminates nearly all contacts: when refused, QwenOFT repeatedly commands nearly the same direction and exhausts the step budget in most runs.
In \sys{}, routes are planned on board with whole-body clearance, yielding zero rotor contact.
Its twelve misses are all collision-free: five select the wrong object, and seven stop outside tolerance or mistime completion.

\subsection{Long-Horizon Transfer with an Induced Drop}
\label{sec:exp_long}
\begin{table}[!t]
\centering
\caption{Requests of the episode and what the vehicle returned}
\label{tab:requests}
\setlength{\tabcolsep}{3pt}
\begin{tabular*}{\columnwidth}{@{\extracolsep{\fill}}llrrll@{}}
\toprule
No. & Request & Start & Dur. & Corr. & Status\\
 & & (s) & (s) & (mm) & \\
\midrule
1 & \skill{navigate}, laboratory & 5.7 & 32.0 & -- & done\\
2 & \skill{navigate}, white table & 39.1 & 12.2 & -- & done\\
3 & \skill{pull}$^{\ast}$ & 53.5 & 32.3 & 19.1 & done; \SI{12.3}{cm}\\
4 & \skill{pick}$^{\ast}$ & 87.9 & 20.8 & 11.0, 9.8 & done; held \emph{yes}\\
5 & \skill{navigate}, storeroom & 110.2 & 47.9 & -- & fault: object lost\\
6--8 & \skill{retreat} ($\times3$) & 160.4 & 24.1 & -- & done\\
9 & \skill{pick}$^{\ast}$ & 195.0 & 6.9 & -- & fault: no candidate\\
10 & \skill{pick}$^{\ast}$ & 207.4 & 34.3 & 11.8 & done; held \emph{yes}\\
11 & \skill{navigate}, storeroom & 244.0 & 81.8 & -- & done\\
12 & \skill{navigate}, workbench & 331.9 & 23.5 & -- & done\\
13 & \skill{place}$^{\ast}$ & 358.9 & 35.9 & -- & done; placed \emph{yes}\\
14 & \skill{navigate}, laboratory & 399.7 & 104.3 & -- & done\\
15 & \skill{navigate}, white table & 509.3 & 12.3 & -- & done\\
16 & \skill{push}$^{\ast}$ & 525.1 & 33.4 & 18.5 & done; \SI{12.3}{cm}\\
\bottomrule
\end{tabular*}
\par\smallskip
\begin{minipage}{\columnwidth}\footnotesize
$^{\ast}$With a pixel selected in the nose image. Corr.: corrections the vehicle applied to its target estimate.
\end{minipage}
\end{table}

The third experiment runs in MuJoCo under the parameters of Table~\ref{tab:params}, with simulator masks randomly eroded, dilated, or omitted; a prior topological map lists places and routes, not object positions.
The agent must move a blue handle from inside one of two drawer units to a workbench in another room and close every opened drawer; unknown to the agent, the simulator displaces the handle from the closed gripper en route.
In the reported episode (Figs.~\ref{fig:system} and~\ref{fig:episode}, Table~\ref{tab:requests}), the agent declared completion after 16 requests in \SI{560}{s}, passing an offline state check.
For \SI{90}{\percent} of this time, the vehicle executed requests unattended, averaging \SI{31}{s} each (Fig.~\ref{fig:episode}b).

\emph{The three properties.}
Persistence: pre-contact refinements shifted the four target estimates by \SIrange{1}{2}{cm} (Table~\ref{tab:requests}), comparable to the \SI{2}{cm} handle width.
Feasibility: every manipulation motion passed~\eqref{eq:feasible}, and offline replay confirmed at least \SI{5.7}{cm} rotor clearance; Request~9, a \skill{pick} with no feasible grasp, aborted after a \SI{0.20}{m} pre-grasp backoff before target approach.
Verifiability: all three confirmations returned \emph{yes}, matching the offline state check.

\emph{Loss and recovery.}
Upon displacement, the fingers closed to zero, and \SI{0.43}{s} later the vehicle reported the loss and hovered (Fig.~\ref{fig:episode}c).
This cue observes the hand rather than the object, so the fault report carries no drop location and searching fell to the agent, whose third retreat brought the handle into the nose-camera view.
The first recovery \skill{pick} found no grasp and aborted before approach; the second grasped the flat-lying handle from above, \SI{84}{s} after the drop.

\subsection{Limitations}
All experiments evaluate the integrated system in simulation, with simulator-assisted segmentation where noted.
CrossFly reflects a system-level contrast between RGB-only policies and an onboard depth, LiDAR, and place-map stack, and the cross-room transfer is a single episode.

\section{Conclusion}
\label{sec:conclusion}
\sys{} enables a general-purpose computer-use agent to operate an aerial manipulator by closing each request on board: the vehicle keeps the selection valid, verifies whole-body feasibility before each manipulation, and confirms what the motion achieved.
In simulation, this design sufficed for contact tasks on AM-Bench, contact-free navigation in CrossFly, and drop recovery in a long-horizon cross-room transfer.
Real-world flight validation is left to future work.

\bibliographystyle{IEEEtran}
\bibliography{references}
\end{document}